%% file: paper.tex
\documentclass[12pt,journal,compsoc,onecolumn]{IEEEtran}

\usepackage{cite}

\usepackage{amsmath, amssymb, amsfonts, bm}

\usepackage{algorithmic}
\usepackage{graphicx}
\usepackage{textcomp}
\usepackage{xcolor}

\usepackage{pifont}
\usepackage{multirow}

\newtheorem{proposition}{Proposition}
\newtheorem{definition}{Definition}
\newtheorem{proof}{Proof}

\title{Composite Stability of Graph ConvNets}
\author{Hichem Sahbi \\
$ $ \\
Sorbonne University, CNRS, LIP6,  F-75005, Paris, France}

\let\OLDthebibliography\thebibliography
\renewcommand\thebibliography[1]{
  \OLDthebibliography{#1}
  \setlength{\parskip}{1pt}
  \setlength{\itemsep}{0pt plus 0.3ex}
}

\begin{document}

\maketitle
\begin{abstract}
Skeleton-based action recognition has achieved remarkable progress through deep learning, yet its success remains tethered to the availability of massive, manually labeled datasets—an acquisition process that is notoriously labor-intensive. While Active Learning (AL) has emerged as a promising strategy to mitigate this dependency, existing state-of-the-art approaches typically rely on selection heuristics that lack a rigorous theoretical foundation. In this paper, we propose a novel, label-efficient framework that shifts the paradigm from heuristic sampling to a principled probabilistic display model. Our approach adaptively designs unlabeled exemplars by optimizing a global objective that balances data representativity, diversity, and uncertainty. To ensure these exemplars remain faithful to the underlying data distribution, this design is conducted within a latent space governed by Invertible Graph Convolutional Networks (GCNs). A primary contribution of this work is the introduction of a Composite Stability constraint; by regularizing the network’s global Jacobian, we preserve high expressive capacity while maintaining end-to-end stability. This allows the GCN to model complex, non-linear manifolds while ensuring the bi-directional stability required for in-distribution exemplar design. Extensive experiments on two benchmark skeleton recognition tasks showcase the effectiveness of our proposed method against the related work.
\end{abstract}

\section{Introduction} \label{sec:intro} Skeleton-based action recognition is a pivotal challenge in image processing and pattern recognition, centered on the analysis of skeletal joints to model human motion dynamics. By exploiting the sparse and structured nature of skeletal data, this paradigm offers distinct advantages in scenarios where cluttered backgrounds or varying illumination conditions render appearance-based modeling ineffective. The realm of skeleton-based recognition evolved from handcrafted feature design~\cite{Yun2012,refref18,Ji2014,Li2015a,refref40,refref41,refref59,refref39}—including joint angles and relative distances—to more sophisticated manifold learning techniques~\cite{RiemannianManifoldTraject,refref61,Huangcc2017,ref23}. The current landscape is led by deep learning architectures \cite{refref10}, where recurrent neural networks~\cite{Du2015,Liu2016,Zhua2016,Zhang2017b,GCALSTM,DeepGRU} initially pioneered the capture of temporal sequences. More recently, Graph Convolutional Networks (GCNs) have emerged as the dominant framework, leveraging the inherent graph structure of the human skeleton to capture intricate spatial and temporal patterns~\cite{Jiang2020,Song2017,Liu2021,sahbi2,sahbi1}. These architectures demonstrate a capacity for modeling complex spatio-temporal motion dependencies, setting the state-of-the-art for robust action recognition.

\indent Although the progress achieved by these learning models, their efficacy is fundamentally contingent upon the availability of exhaustive, hand-labeled datasets. The acquisition of such sequences, however, presents a significant bottleneck, as the frame-wise manual annotation of skeleton sequences imposes a prohibitive labeling overhead. To mitigate this dependency, several solutions have emerged, ranging from data augmentation~\cite{DA2} and transfer learning~\cite{TL1} to self-supervised paradigms~\cite{SS1}. Yet, these solutions often operate under the assumption that {\it a priori knowledge} alone can bridge the performance gap, whereas labeled data remain paramount. Active Learning (AL) offers a more surgical alternative by adaptively querying an expert ({\it oracle}) for only the most informative samples~\cite{Burr2009}; AL selects samples by quantifying their impact on the learning model, typically through criteria such as diversity~\cite{Ref50a,Ref51a}, uncertainty~\cite{SS1,Ref54,Ref56,Ref57,Culotta2005}, or representativeness~\cite{du2022efficient,cai2022self,kondo2023active}. Techniques such as margin sampling~\cite{zhao2023uncertainty,kim2023batch} and coverage maximization~\cite{wu2022adaptive,zhang2022multi} exemplify these efforts. Nonetheless, current methods for identifying these subsets remain largely tethered to heuristics, lacking a rigorous, theoretically grounded framework. This reliance on ad hoc sampling restricts the optimality of the selected data, ultimately hindering label-efficiency and accuracy of the learning process.

\indent Addressing these limitations, we introduce a principled probabilistic framework for label-efficient skeleton-based recognition. Our primary contribution shifts the paradigm from passive sample selection to an adaptive {\it display model} design. We formulate the acquisition of unlabeled exemplars as the solution to a global optimization problem that balances representativity, diversity, and uncertainty. In order to handle the complexity of nonlinear data manifolds, this design process is conducted within a {\it latent} space governed by an Invertible GCN. Specifically, we introduce a {\it Composite Stability} regularizer that constrains the network's end-to-end Jacobian. Unlike alternative methods that impose rigid orthogonality on individual layers—often resulting in "local stiffening" and reduced expressivity—our formulation enables global stability without sacrificing the GCN's ability to progressively capture complex human motion dynamics. This allows GCNs to preserve high expressive capacity while maintaining the bi-directional stability required for in-distribution exemplar design. Extensive experiments on two challenging skeleton benchmarks showcase the gain of our approach w.r.t. the related work.
\section{Display Design Model}

Our Active Learning (AL) solution integrates two main components: a {\it display model} for informative data acquisition and a {\it learning model} for label-frugal classification. Given an unlabeled data pool $\mathcal{U} = \{\mathbf{x}_1, \dots, \mathbf{x}_N\} \subset \mathbb{R}^d$, each iteration $t \in \{0, \dots, T-1\}$ involves constructing a subset $\mathcal{D}_t$ (the display; a set of $K$ exemplars) relying on $\mathcal{U}$. After an oracle provides labels $\mathcal{Y}_t$, a classifier $f_t$ is updated on the cumulative dataset $\cup_{k=0}^t (\mathcal{D}_k, \mathcal{Y}_k)$. This process repeats until achieving target accuracy or exhausting the labeling budget. \\
In this section, we introduce a model that \textit{flexibly designs} displays instead of merely sampling static points from $\mathcal{U}$. The core principle of our approach is an adversarial design that selects diverse, representative, and uncertain points to maximally challenge the current classifier $f_t$ leading to a better classifier $f_{t+1}$ at the subsequent AL iteration. We employ a probabilistic framework to construct the display $\mathbf{V} \in \mathbb{R}^{d \times K}$. For each column $\mathbf{V}_k$, we define a conditional probability distribution $\mu_{ik}$ quantifying the membership/contribution of each unlabeled point $\mathbf{x}_i \in \mathcal{U}$ to the formation of $\mathbf{V}_k$. We propose to find the memberships $\bm{\mu} = \{\mu_{ik}\}$ and the display $\mathbf{V}$ as the minimum of the following constrained loss
\begin{equation}\label{activelearning}
\begin{aligned}
\min_{\bm{\mu} \in \Omega, \mathbf{V}} \quad & \underbrace{\text{Tr}(\bm{\mu} \ D(\mathbf{X}, \mathbf{V})^\top)}_{\text{Representativity}} + \underbrace{\alpha \ \mathbf{1}_K^\top \ \mathbf{S} \ \mathbf{1}_{K'}}_{\text{Diversity}} \\
& + \underbrace{\beta \ \text{Tr}(\mathbf{V}^\top \mathbf{V})}_{\text{Uncertainty}} + \underbrace{\gamma \ \text{Tr}(\bm{\mu}^\top \log \bm{\mu})}_{\text{Regularization}},
\end{aligned}
\end{equation}

\noindent where $\Omega = \{\bm{\mu} : \bm{\mu} \geq \mathbf{0}, \mathbf{1}_N^\top \bm{\mu} = \mathbf{1}_K^\top\}$ enforces column-stochasticity; being $\mathbf{1}_N$, $\mathbf{1}_K$, $\mathbf{1}_{K'}$  vectors of $N$, $K$ and $K'$ ones respectively, and $\text{Tr}$ the matrix trace operator. The {representativity} term ensures realistic samples by minimizing divergence (distance $D$) between $\mathbf{V}$ and input data matrix $\mathbf{X}$ (filled with $\cal U$); {diversity} prioritizes exploration by pushing the $K$ exemplars in $\mathbf{V}$ away from the $K'$ previously labeled exemplars $\mathbf{H}$ with each entry of $\mathbf{S}$ defined as $\mathbf{S}_{k,k'}= \exp ( -{\|\mathbf{V}_k - \mathbf{H}_{k'}\|^2}/{\sigma})$; the  {uncertainty} targets exemplars $\mathbf{V}$ within ambiguous decision boundaries; and the {regularization} term promotes uniformly distributed memberships when {\it no a priori} about the three other terms is considered. In the aforementioned  loss, $\alpha, \beta, \gamma \geq 0$  control the contribution of each term and their setting is described subsequently.\\  
The gradient optimality conditions of Eq.~\ref{activelearning} yield the following iterative fixed-point solution:
\begin{equation}\label{active1} 
\begin{aligned}
\bm{\mu}^{(\tau+1)} &= \hat{\bm{\mu}}^{(\tau+1)} \text{diag}(\mathbf{1}_N^\top \hat{\bm{\mu}}^{(\tau+1)})^{-1} \\
\mathbf{V}^{(\tau+1)} &= \hat{\mathbf{V}}^{(\tau+1)} \left[ \text{diag}(\mathbf{1}_N^\top \bm{\mu}^{(\tau)}) + \beta \mathbf{I} \right]^{-1}
\end{aligned}
\end{equation}
where $\hat{\bm{\mu}}^{(\tau+1)}$, $\hat{\mathbf{V}}^{(\tau+1)}$ equate
\begin{equation} 
\begin{aligned}
\hat{\bm{\mu}}^{(\tau+1)} &= \exp \left( -\frac{1}{\gamma} d(\mathbf{X}, \mathbf{V}^{(\tau)}) \right) \\
\hat{\mathbf{V}}^{(\tau+1)} &= \mathbf{X} \bm{\mu}^{(\tau)} - \frac{2\alpha}{\sigma} \left[ \mathbf{V}^{(\tau)} \text{diag}(\mathbf{1}_{K'}^\top \mathbf{S}^\top) - \mathbf{H S^\top} \right].
\end{aligned}
\end{equation}

Details of the proof are omitted and follow the gradient optimality conditions. In this solution, $\bm{\mu}$ shows an inverse correlation between data point distances and membership values. Considering  $\bm{\mu}$,  exemplars in $\mathbf{V}$ are constructed as normalized linear combinations of input data points $\mathbf{X}$ weighted by their memberships, disrupted by a repulsive potential field (scaled by $\alpha$) that ensures the mass of $\bm{\mu}$ is pushed toward unexplored data manifolds. To ensure the model is self-adaptive, $\alpha$  and $\beta$ are set to make the impact of the underlying terms equally proportional, and this corresponds to $\alpha=\frac{1}{KK'}$ and $\beta=\frac{1}{Kd}$. Note that $\sigma$ is set proportionally to $\alpha$ which also reduces the total number of hyper-parameters. Finally, since $\gamma$ acts as a scaling factor that controls the shape of the exponential solution, its setting is iteration-dependent and proportional to the input of that exponential (i.e., $\log(\hat{\bm{\mu}}^{(\tau+1)})$), so in practice $\gamma = \frac{1}{NK} \|\log(\hat{\bm{\mu}}^{(\tau+1)})\|_1$. The optimization process starts with random initialization and converges to a solution $(\tilde{\bm{\mu}}, \tilde{\mathbf{V}})$ within few iterations; this solution defines the subsequent display ${\cal D}_{t+1}$ used to train $f_{t+1}$.\\
\indent In what follows, we consider two approaches for this solution: identifying exemplars directly in the \textit{ambient} (input) space, or performing the selection within a \textit{latent} space and mapping exemplars back via an invertible and stable GCN. As showcased in Section~\ref{model} (and also later in experiments), the latent mapping provides a significant performance boost to the AL process.

\section{Stable Learning Model} \label{model}
\def\SS{{\cal S}}
\def\E{{\cal E}}
\def\A{{\bf A}}
\def\F{{\cal F}}
\def\UU{{\bf U}} 
\def\W{{\bf W}}
\def\WW{{\bf W}}
\def\N{{\cal N}}

The efficacy of our active learning framework rests upon the fidelity of the display selection model. For designed exemplars to be meaningful, they must strictly adhere to the underlying data distribution; however, direct optimization in the input space is often ill-posed when data resides on complex, nonlinear manifolds. Without an explicit parameterization of these manifolds, the optimization in Eq. \ref{activelearning} lacks the structural guarantees necessary to ensure designed displays remain within the data distribution, frequently leading to \textit{out-of-distribution exemplars} and degraded active learning performance. To resolve this, we enforce a bi-directional stability constraint that controls the conditioning of the network's end-to-end transformation.

\subsection{Our Graph ConvNet Model}
Let $\SS=\{\mathcal{G}_i=(\mathcal{V}_i, \E_i)\}_i$ denote a collection of graphs with associated signals $\{\phi(u) \in \mathbb{R}^s: u \in \mathcal{V}\}$. We formally define a GCN as a multi-layered function $f$ parameterized by $\theta = \{ \WW^1, \dots, \WW^L \}$. This architecture encapsulates both message passing and convolutional layers as well as fully connected and classification layers, so as the $\ell$-th layer output can be subsumed as $\phi^\ell = g_\ell({\WW^\ell}^\top \phi^{\ell-1})$; being $g_\ell$ a nonlinear activation. To enable reliable exemplar design, $f$ must be both invertible and stable. Invertibility ensures a \textit{bijective mapping}, guaranteeing a one-to-one correspondence that prevents dimensionality collapse and preserves a smooth topological transformation of data across layers. Specifically, the invertibility of $f$ allows us to explicitly derive the inverse mapping $f^{-1}(\phi^L) = \phi^1$ via the recursive relation $\phi^{\ell-1} = (\WW^{\ell \top})^{-1} g_\ell^{-1}(\phi^\ell)$, provided that $\{g_\ell\}_\ell$ are bijective. Stability further mandates that the network is bi-Lipschitzian, characterized by bounded Lipschitz-constants $K$ and $M$ for the forward and inverse mappings, respectively.

\begin{definition}[Stability] \it An invertible network $f : \mathbb{R}^d \rightarrow \mathbb{R}^d$ is termed bi-Lipschitzian if $f$ is $K$-Lipschitz continuous and its inverse $f^{-1}$ is $M$-Lipschitz continuous.
\end{definition}

\noindent While minimizing $K$ and $M$ for any arbitrary nonlinear function $f$ is notoriously difficult \cite{heinonen2005lectures}, our GCN design enables both constants to be tightly bounded. This is initially achieved by enforcing a {\it layer-wise} spectral margin around the entries of $\{\WW^{\ell \top} \WW^\ell\}_\ell$ as shown in the following proposition. 
\begin{proposition}[Layerwise Stability]\it
Provided that the activation derivative bounds $l \leq |g'_\ell(\cdot)| \leq u$, and $\{\WW^\ell \}_\ell$ satisfy 
\begin{equation}\label{eq00000} 
  \left| \WW^{\ell\top} \WW^\ell - c_\ell \mathbf{I} \right|_{i,j} \leq \epsilon,
\end{equation}  
the bi-directional stability constant $KM$ of $f$ is bounded as
\begin{equation}\label{bound0} 
\begin{array}{cccc}
 & KM &\leq& \displaystyle  \left( \frac{u}{l} \right)^L \cdot \prod_{\ell=1}^L \kappa(\WW^\ell), \\
 &   &\leq & \displaystyle  \ \ \ \ \ \ \ \ \ \ \ \ \ \ \ \ \ \  \left( \frac{u}{l} \right)^L  \cdot \left(\sqrt{\frac{c_\ell + (d-1)\epsilon}{c_\ell - (d-1)\epsilon}}\right)^{L}.
\end{array} 
  \end{equation}
\end{proposition}

\begin{proof}[of Proposition 1]
The network mapping $f$ is defined as the composition $f = \phi_L \circ \phi_{L-1} \circ \dots \circ \phi_1$, where $\phi^\ell = g_\ell({\WW^\ell}^\top \phi^{\ell-1})$. The bi-directional stability constant $KM$ of the composition satisfies:
\begin{equation}
KM \leq \prod_{\ell=1}^L \kappa(g_\ell) \kappa(\WW^\ell)
\end{equation}
Given the activation derivative bounds $l \leq |g'_\ell(\cdot)| \leq u$, the condition number of the nonlinearity satisfies $\kappa(g_\ell) \leq \frac{u}{l}$. Substitution into the product yields the first inequality:
\begin{equation}
KM \leq \left( \frac{u}{l} \right)^L \cdot \prod_{\ell=1}^L \kappa(\WW^\ell)
\end{equation}
To derive the second inequality, let $\mathbf{G}_\ell = \WW^{\ell\top} \WW^\ell$. The constraint $|\mathbf{G}_\ell - c_\ell \mathbf{I}|_{i,j} \leq \epsilon$ from Eq. \ref{eq00000} ensures that for any eigenvalue $\xi$ of $\mathbf{G}_\ell$, the \textit{Gershgorin Disc Theorem} implies $\xi \in [c_\ell - (d-1)\epsilon, \ c_\ell + (d-1)\epsilon]$. The condition number for the $\ell$-th layer weight matrix is bounded by the square root of the ratio of these spectral extremes:
\begin{equation}
\kappa(\WW^\ell) = \sqrt{\frac{\xi_{max}}{\xi_{min}}} \leq \sqrt{\frac{c_\ell + (d-1)\epsilon}{c_\ell - (d-1)\epsilon}}
\end{equation}
Replacing each $\kappa(\WW^\ell)$ term in the product with this upper bound results in the final bound:
\begin{equation}
KM \leq \left( \frac{u}{l} \right)^L \cdot \left(\sqrt{\frac{c_\ell + (d-1)\epsilon}{c_\ell - (d-1)\epsilon}}\right)^{L}
\end{equation}\hfill \ensuremath{\blacksquare}
\end{proof}

As $\epsilon \to 0$, each layer becomes a $c_\ell$-scaled isometry; even for $c_\ell \neq 1$, the spectral norms satisfy $\|\WW^\ell \|_2 = \sqrt{c_\ell}$ and $\|(\WW^\ell)^{-1} \|_2 = 1/\sqrt{c_\ell}$, preserving a condition number of $\kappa(\WW^\ell) = 1$. Consequently, the global $KM$ bound reaches its smallest possible value, determined solely by the activation bounds. By further ensuring the ratio $u/l$ remains close to unity, we mitigate the exponential growth of the stability constant across depth $L$, rendering $f$ and $f^{-1}$ approximately $1$-Lipschitzian. To guarantee this stability through the nonlinearities, in practice, (i) we employ the bijective Leaky-ReLU activations where the slopes of the positive and negative parts are explicitly set to $u=0.99$ and $l=0.95$, respectively, and (ii) we minimize the c-scaled orthogonality criterion together with cross-entropy (CE) resulting into  
\begin{equation}\label{eq_relaxed_local_c} 
\min_{\theta} \ \text{CE}(f; \theta) + \lambda \sum_{\ell=1}^L \left\| \max\left(0, \left| \WW^{\ell \top} \WW^\ell - c_\ell \mathbf{I} \right| - \epsilon \right) \right\|_F^2,
\end{equation}
where the layerwise adaptive scaling $c_\ell$ is set in practice to the mean of the diagonal entries in $\WW^{\ell \top} \WW^\ell$, i.e.,  $c_\ell=\text{Tr}(\WW^{\ell \top} \WW^\ell)/d$, and $\lambda\gg0$ (slightly overestimated in pratice to $10^3$) in order to guarantee Eq.~\ref{eq00000}. This formulation leads to small  $K$ and $M$ ensuring that a slight update to an exemplar in the latent space (when using Eq.~\ref{active1}) results in a similarly controlled update in the ambient space. This stability effectively constrains the designed exemplars to the data manifold by ensuring $f^{-1}$ does not excessively stretch or contract these exemplars.

\subsection{Composite Stability}
In the aforementioned formulation, enforcing stability strictly at the layer-wise level introduces a significant trade-off. By requiring every layer to be near-orthogonal (up to $\epsilon$), we induce a \textit{local stiffening} of the network. This rigidity restricts each layer parameters to the orthogonal group, severely limiting the \textit{expressivity} required to perform non-orthogonal feature mappings---such as the complex warping and folding of space necessary to collapse intra-class variance. To maximize performance, we require a formulation that favors global-wise (instead of local-wise) stability, allowing for high expressivity mappings that remain bi-directionally stable across the end-to-end transformation. \\
\indent To recover the necessary expressivity without sacrificing bi-directional stability, we consider the \textit{Jacobian} $J_f(x) = \frac{\partial f}{\partial x}$ as the true operator governing the network's conditioning. Bi-directional stability is ultimately determined by the Jacobian condition number:
\begin{equation} 
KM = \|J_f(x)\|_2 \cdot \|J_f(x)^{-1}\|_2 = \kappa(J_f(x)).
\end{equation}
\begin{proposition}[Composite Stability]\it
  Provided that the activation derivative bounds $l \leq |g'_\ell(\cdot)| \leq u$, and the {composite operator} $\WW_{comp} = \WW^L \WW^{L-1} \dots \WW^1$ satisfies
\begin{equation}\label{eq11111} 
  \left| \WW_{comp}^\top \WW_{comp} - c \mathbf{I} \right|_{i,j} \leq \epsilon',
\end{equation}  
the bi-directional stability constant $KM$ of $f$ is bounded as
\begin{equation}\label{bound1} 
\begin{array}{cccc}  
& KM &\leq & \displaystyle \left( \frac{u}{l} \right)^L \cdot \kappa(\WW_{comp}), \\ 
  &  &  \leq  & \displaystyle  \ \ \ \ \ \ \ \ \ \left( \frac{u}{l} \right)^L \cdot  \sqrt{\frac{c + (d-1)\epsilon'}{c - (d-1)\epsilon'}}.
\end{array}                                               
\end{equation}
\end{proposition}
\begin{proof}[of Proposition 2]
The Jacobian of the network mapping is given by $\mathbf{J}_f = \mathbf{D}_L \WW^{L\top} \dots \mathbf{D}_1 \WW^{1\top}$, where $\mathbf{D}_\ell = \text{diag}(g'_\ell)$. By the sub-multiplicative property of the condition number and the activation bound $\kappa(\mathbf{D}_\ell) \leq u/l$, we have:
\begin{equation}
\begin{array}{ccc}
  KM = \kappa(\mathbf{J}_f) &\leq& \displaystyle \prod_{\ell=1}^L \kappa(\mathbf{D}_\ell) \cdot \kappa(\WW^L \dots \WW^1) \\
                            & \leq& \displaystyle  \left( \frac{u}{l} \right)^L \kappa(\WW_{comp})
\end{array}                                    
\end{equation}
We bound $\kappa(\WW_{comp})$ via the composite Gram matrix $\mathbf{G}_{comp} = \WW_{comp}^\top \WW_{comp}$. Given the constraint $|\mathbf{G}_{comp} - c \mathbf{I}|_{i,j} \leq \epsilon'$ from Eq. \ref{eq11111}, the \textit{Gershgorin Disc Theorem} defines the spectral range for any eigenvalue $\zeta$ of $\mathbf{G}_{comp}$ as:
\begin{equation}
\zeta \in [c - (d-1)\epsilon', \ c + (d-1)\epsilon']
\end{equation}
The condition number of the composite transformation is thus:
\begin{equation}
\kappa(\WW_{comp}) = \sqrt{\frac{\zeta_{max}}{\zeta_{min}}} \leq \sqrt{\frac{c + (d-1)\epsilon'}{c - (d-1)\epsilon'}}
\end{equation}
Substituting this spectral bound into the global expression for $KM$ yields the final result:
\begin{equation}
KM \leq \left( \frac{u}{l} \right)^L \cdot \sqrt{\frac{c + (d-1)\epsilon'}{c - (d-1)\epsilon'}}
\end{equation}\hfill \ensuremath{\blacksquare}
\end{proof}

\noindent The core benefit of this bound\footnote{which is tighter than bound in Eq.~(\ref{bound0}), even under loose  $\epsilon'$-setting, e.g.,  $\epsilon'=(L-1)\epsilon$.} is the relaxation of local constraints: unlike the rigid layer-wise criteria in Eq. \ref{eq00000}, which force every layer to be near-isometric, the composite stability bound allows the $\{\WW^\ell\}^\ell$ parameters to change freely, provided the final product---the Jacobian---is well-conditioned. Hence, the objective function in (\ref{eq_relaxed_local_c}) can be updated as
\begin{equation}\label{eq_global} 
\min_{\theta} \ \text{CE}(f; \theta) + \lambda \left\| \max\left(0, \left| \WW_{comp}^\top \WW_{comp} - c \mathbf{I} \right| - \epsilon' \right) \right\|_F^2,
\end{equation}
where the adaptive scaling $c$ is now global and set in practice to the mean of the diagonal entries in $\WW_{comp}^{\top} \WW_{comp}$, i.e.,  $c=\text{Tr}(\WW_{comp}^{\top} \WW_{comp})/d$. With this formulation, individual layers are no longer constrained; they are free to undergo significant spectral stretching or contraction---inducing high local condition numbers $\kappa(\WW^\ell)$---so long as subsequent layers in the network counteract these distortions. This "warping and restoring" of signal energy allows the GCN to learn highly nonlinear, expressive feature representations, such as collapsing intra-class variance or performing complex manifold projections, that are infeasible under local orthogonality. By focusing the regularizer on $\WW_{comp}$, we maintain global bi-directional stability and bijectivity without sacrificing the geometric flexibility essential for bi-directional GCN learning.

\begin{figure*}[t!]
  \begin{center}
    \centerline{\scalebox{0.39}{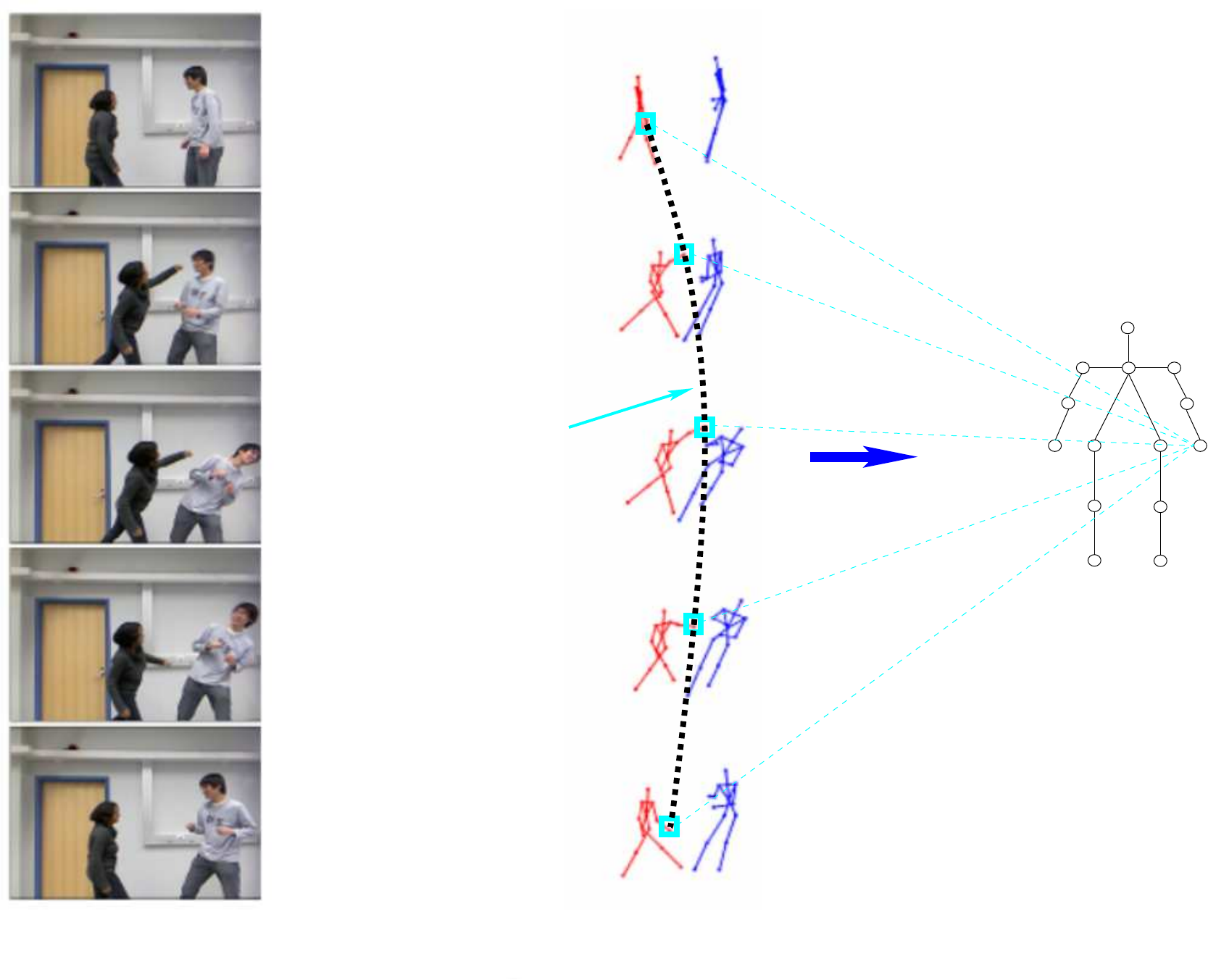}}
\caption{This figure shows the whole keypoint tracking and description process.} \label{fig1}
\end{center}
\end{figure*}

\section{Experiments}
This section assesses the efficacy of our {label-frugal framework} against baseline GCNs for skeleton-based action recognition using the {SBU Interaction} \cite{Yun2012} and {First Person Hand Action (FPHA)} \cite{refref11} datasets. The SBU dataset, acquired via Microsoft Kinect, consists of 282 sequences featuring two-person interactions across eight action classes. Each interaction is modeled by dual 15-joint skeletons with 3D coordinate trajectories; evaluation adheres to the standard protocol defined in \cite{Yun2012}. The FPHA dataset comprises 1,175 sequences across 45 distinct hand-action categories, characterized by significant intra-class variations in execution style, speed, scale, and perspective. Hand skeletons are represented by 21 joints, and we adopt the 1:1 experimental setting from \cite{refref11}, using 600 sequences for training and 575 for testing. Performance is measured using \textit{mean classification accuracy} across all action categories. \\

\begin{table}[t!]
 \begin{center}
\resizebox{0.69\columnwidth}{!}{
  \begin{tabular}{cll}    
   \rotatebox{0}{Labeling rates}  &     \rotatebox{0}{Accuracy}  & \rotatebox{0}{Observation}  \\
 \hline
  \hline
    100\%    &    98.40     & Baseline GCN (not label-efficient)\\
     \hline
    \multirow{5}{*}{\rotatebox{0}{15\%}}     & 69.23    & wo display model (random display)  \\
                                  & 63.82   & + display model + ambient   \\
                                 &   \underline{75.38}   & + display model + LWS latent  (our) \\
                                  &   \bf81.91   & + display model + CS latent  (our) \\
                                  &56.92    & uncertainty (margin-based) \\                                                                                                                                          & 66.15  & diversity (coreset-based)\\                                        
    \hline
      \multirow{5}{*}{\rotatebox{0}{7\%}}   & \underline{56.68}  & wo display model (random display)  \\
                                             & 52.34  & + display model + ambient   \\
                                            & 53.91  & + display model +LWS  latent  (our) \\                 
                                  & \bf65.39  & + display model + CS latent  (our) \\                 
                                             & 30.41  & uncertainty (margin-based) \\                                                                                                                                                                              & 55.29   & diversity (coreset-based)\\                                        
    \hline 
        \multirow{5}{*}{\rotatebox{0}{3\%}} & 29.03 & wo display model (random display) \\
                                             & \underline{34.26}  & + display model + ambient    \\
                                                                   & \bf37.56  & + display model + LWS latent  (our) \\
                                  & \bf37.56  & + display model + CS latent  (our) \\
                                             & 29.23  & uncertainty (margin-based) \\                                                                                                                                                                              & 29.23  & diversity (coreset-based) \\                                        
    \hline

  \end{tabular}}
\end{center}
\caption{This table shows detailed performances and ablation study on SBU for different  labeling rates. Here ``wo'' stands for ``without'';  LWS stands for layerwise stability  while CS stands for composite stability.  All experiments (with layerwise and composite stability regularizations) are achieved with $\epsilon=0.01$. Best results are shown in bold and second best results underlined.}\label{table21}
\end{table}

\noindent {\bf Input graphs.} We define each skeleton sequence $\{S^t\}_t$ as a temporal series of 3D joint coordinates $S^t=\{\hat{p}_j^t\}_j$ at each frame $t$. A joint's movement is tracked via its trajectory $\{\hat{p}_j^t\}_t$. The input graph $\mathcal{G} = (\mathcal{V},\mathcal{E})$ is constructed with nodes $v_j \in \mathcal{V}$ representing individual trajectories, while edges $(v_j, v_i) \in \mathcal{E}$ encode {spatial structural dependencies} between neighboring joints. To standardize input, we partition each trajectory into $M_c=4$ uniform temporal segments. Coordinates are pooled (averaged) within these segments, and their centroids are concatenated to yield a trajectory descriptor $\psi(v_j) \in \mathbb{R}^{s}$ with $s=3M_c$. This \textit{temporal chunking} ensures the representation remains invariant to varying frame rates and sequence durations while preserving essential motion dynamics \cite{sahbi3} (see Fig.~\ref{fig1}). \\

\noindent {\bf Implementation details.} All GCN models are optimized using {Adam} for $2700$ epochs, with batch sizes of $200$ for SBU and $600$ for FPHA. We use a momentum of $0.9$, and the global learning rate $\nu$ is modulated by a {dynamic scheduler} based on the convergence rate of Eqs.~(\ref{eq_relaxed_local_c}) and (\ref{eq_global}). Specifically, $\nu$ is attenuated by a factor of $0.99$ if the rate of loss reduction decelerates, and amplified by $1/0.99$ otherwise. Training is conducted on a GeForce GTX 1070 GPU (8 GB); {no dropout or data augmentation} is applied, ensuring performance gains are strictly related to our method. The SBU architecture employs three layers of ``mono-head attention + 8-filter convolutions,'' followed by a fully connected classifier. The FPHA architecture is scaled to 16 filters to accommodate higher category complexity. While both baselines achieve high accuracy (see baselines in Tables~\ref{table21}--\ref{table22}), our objective is to maximize their \textit{label-efficiency} while maintaining robust performances  w.r.t. the underlying fully-supervised GCN models.\\

 \begin{table}[t!]
 \begin{center}
\resizebox{0.69\columnwidth}{!}{
  \begin{tabular}{cll}    
   \rotatebox{0}{Labeling rates}  &     \rotatebox{0}{Accuracy}  & \rotatebox{0}{Observation}  \\
 \hline
  \hline
    100\%    &    88.17     & Baseline GCN (not label-efficient)\\
     \hline
    \multirow{5}{*}{\rotatebox{0}{15\%}}     &40.52 & wo display model (random display)  \\
                                             & {47.13}   & + display model + ambient   \\
                                  &  \underline{49.04}  & + display model + LWS latent   (our) \\
                                                                    & \bf 51.13  & + display model + CS latent   (our) \\
                                                & 41.73  & uncertainty (margin-based) \\                                                                                                                                                                            &   46.26   & diversity (coreset-based)\\         
                                  
    \hline
      \multirow{5}{*}{\rotatebox{0}{7\%}}   & 32.17   & wo display model (random display)  \\
                                             & \underline{38.95}  & + display model + ambient   \\
                                  &\bf40.69   & + display model  + LWS latent  (our) \\
                                  &\bf40.69   & + display model  + CS  latent  (our) \\
                                             &33.04  & uncertainty (margin-based) \\                                                                                                                                                                             & 36.69   & diversity (coreset-based)\\                                        
    \hline 
        \multirow{5}{*}{\rotatebox{0}{3\%}} & 21.04    & wo display model (random display)  \\
                                             &  25.56       & + display model + ambient   \\
                                  &\underline{25.64}  & + display model + LWS latent  (our) \\
                                                                  &\bf26.60     & + display model + CS latent  (our) \\
                                             &21.74    & uncertainty (margin-based) \\                                                                                                                                                                             & 24.10  & diversity (coreset-based) \\                                       
      \hline 

  \end{tabular}}
\end{center}
\caption{Same caption as table~1, but for FPHA.}\label{table22}
\end{table}

\noindent{\bf Performances, comparison \& ablation.} Tables~\ref{table21}-\ref{table22} present a comparative analysis and ablation study on the SBU and FPHA datasets. While our display model achieves high accuracy in the {ambient space}, operating within the {latent space} yields superior performance. This gain is particularly significant under {Composite Stability (CS)} regularization, which consistently outperforms {Layerwise Stability (LWS)} by relaxing rigid local (layerwise) constraints in favor of global conditioning. Our framework significantly exceeds the performance of traditional selection strategies, including {random}, {diversity}~\cite{zhang2022multi}, and {uncertainty}~\cite{zhao2023uncertainty}. While {random} remains competitive at higher labeling rates (15\%)~(as widely known, see for instance~\cite{Burr2009} and references therein), its efficacy diminishes at more {frugal regimes ($\leq$ 7\%)}, where principled exemplar selection (design) is critical. Unlike {diversity}, which lacks refinement, or {uncertainty}, which lacks variety, these methods are further limited by the {rigidity} of a fixed pool. In contrast, our model designs  {flexible exemplars} within the latent space of our stable GCNs. By leveraging the superior conditioning of {CS} regularization, our approach ensures back-projected exemplars (displays) remain manifold-consistent in the ambient space, driving substantial gains across different labeling budgets.

\section{Conclusion}
This paper introduces a principled framework for label-efficient skeleton-based recognition, shifting the active learning paradigm from passive selection to {probabilistic display design}. By optimizing a global objective that balances representativity, diversity, and uncertainty, our method designs informative {exemplars} that significantly reduce the manual labeling burden.  The technical core of our contribution is the Composite Stability constraint applied to Invertible GCNs. By regularizing the global Jacobian, we circumvent the {``local stiffening''} associated with the layer-wise constraints, successfully bridging the gap between high model expressivity and bi-directional stability. This ensures a robust mapping between ambient (input) and latent spaces, enabling in-distribution exemplars and thereby accurate GCN classifiers in subsequent active learning iterations. Extensive experiments on the SBU and FPHA benchmarks demonstrate a significant gain for our label-frugal active learning approach relative to the related work, particularly when combined with our bi-directional GCN design on the challenging task of skeleton-based recognition.

\end{document}

%% file: processing.pdf_t
\begin{picture}(0,0)%
\includegraphics{processing.pdf}%
\end{picture}%
\setlength{\unitlength}{4144sp}%
\begingroup\makeatletter\ifx\SetFigFont\undefined%
\gdef\SetFigFont#1#2#3#4#5{%
  \reset@font\fontsize{#1}{#2pt}%
  \fontfamily{#3}\fontseries{#4}\fontshape{#5}%
  \selectfont}%
\fi\endgroup%
\begin{picture}(12699,10296)(7471,-22192)
\put(11184,-16614){\makebox(0,0)[lb]{\smash{{\SetFigFont{17}{20.4}{\rmdefault}{\bfdefault}{\updefault}{\color[rgb]{0,0,0}(raw coordinates)}%
}}}}
\put(15482,-17048){\makebox(0,0)[lb]{\smash{{\SetFigFont{17}{20.4}{\rmdefault}{\mddefault}{\updefault}{\color[rgb]{0,0,0}Temporal Chunking}%
}}}}
\put(19969,-16881){\makebox(0,0)[lb]{\smash{{\SetFigFont{17}{20.4}{\rmdefault}{\bfdefault}{\updefault}{\color[rgb]{0,0,0}$\psi(v)$}%
}}}}
\put(11162,-16164){\makebox(0,0)[lb]{\smash{{\SetFigFont{17}{20.4}{\rmdefault}{\bfdefault}{\updefault}{\color[rgb]{0,0,0}Motion trajectory $(v)$}%
}}}}
\end{picture}%

%% file: paper.bbl
\begin{thebibliography}{1}
\bibitem{aaaaa9}  H. Sahbi.  A particular Gaussian mixture model for clustering and its application to image retrieval.   Soft Computing 12 (7), 667-676
\end{thebibliography}
